\pdfoutput=1
\documentclass[11pt]{article}

\usepackage[T1]{fontenc}
\usepackage[utf8]{inputenc}
\usepackage[a4paper,margin=1in]{geometry}
\usepackage{lmodern}
\usepackage{amsmath}
\usepackage{amssymb}
\usepackage{booktabs}
\usepackage{tabularx}
\usepackage{array}
\usepackage{graphicx}
\usepackage{microtype}
\usepackage{enumitem}
\usepackage{placeins}
\usepackage[font=small,labelfont=bf]{caption}
\usepackage{xurl}
\usepackage{xcolor}
\usepackage{newunicodechar}
\usepackage[numbers,sort&compress]{natbib}
\usepackage{hyperref}

\newunicodechar{−}{\ensuremath{-}}
\newunicodechar{±}{\ensuremath{\pm}}
\newunicodechar{≈}{\ensuremath{\approx}}
\newunicodechar{→}{\ensuremath{\to}}
\newunicodechar{×}{\ensuremath{\times}}
\newunicodechar{≥}{\ensuremath{\geq}}
\newunicodechar{≤}{\ensuremath{\leq}}
\newunicodechar{ℕ}{\ensuremath{\mathbb{N}}}
\newunicodechar{ℝ}{\ensuremath{\mathbb{R}}}
\newunicodechar{…}{\ldots}
\newunicodechar{∣}{\ensuremath{\mid}}
\newunicodechar{∨}{\ensuremath{\vee}}
\newunicodechar{∀}{\ensuremath{\forall}}
\newunicodechar{⊢}{\ensuremath{\vdash}}
\newunicodechar{₁}{\ensuremath{_1}}
\newunicodechar{₂}{\ensuremath{_2}}

\graphicspath{{./}}
\setlist{nosep,leftmargin=*}
\newcolumntype{L}{>{\raggedright\arraybackslash\hspace{0pt}}X}

\hypersetup{
  pdftitle={Training a 4B Lean Prover with Search and Reinforcement Learning: A Matched-Budget Comparison of Expert Iteration and GRPO},
  pdfauthor={Bertil Braun},
  colorlinks=true,
  linkcolor=black,
  citecolor=black,
  urlcolor=blue!55!black,
}

\title{Training a 4B Lean Prover with\\Search and Reinforcement Learning\\[0.5em]\large A Matched-Budget Comparison of Expert Iteration and GRPO}
\author{Bertil Braun\\\small\href{mailto:contact@bertil-braun.de}{contact@bertil-braun.de}}
\date{}

\begin{document}
\maketitle

\begin{abstract}

When a language model learns from its own attempts at a task with a checkable outcome, should it imitate only its successes, or should every step be rewarded by how much it helped? We study this choice in formal theorem proving, where Lean 4 checks every proof exactly. Our prover combines a 4-billion-parameter policy, a 2-billion-parameter value model that estimates how far a proof state is from done, and best-first search, trained in a closed loop on its own search trees. A first reinforcement-learning run raised the share of 2,000 held-out problems from the training distribution that the system proves from 36\% to 62\%. A follow-up study then trained several recipes for the same number of generated search tokens. At the full budget, expert iteration, which fine-tunes on the model's own verified proofs, and the best step-level reward we designed for Group Relative Policy Optimization (GRPO) solved nearly the same number of problems, although GRPO was 3.5 points ahead at half the budget. The value model mattered: swapping in the trained one accounted for roughly 30\% of the first run's gain. Each step-level reward we tested favoured a different unwanted habit, and a cheap evaluation used during training ranked the recipes wrongly. Each comparison rests on a single training run; on miniF2F, outside the training distribution, the strongest variants gained about 6 points.

\end{abstract}

\section{Introduction}

Large language models can write mathematical proofs, but a proof written in natural language can look right and be wrong. Formal proof assistants such as Lean 4~\citep{demoura2021lean4} remove that ambiguity: a proof either checks or it does not. This makes formal theorem proving a clean setting for training language models with reinforcement learning (RL), because the final reward is exact. It is also hard: the model has to write code that a strict checker accepts, often over many steps, using a large library of existing results (Mathlib~\citep{mathlib2020}, here its Lean 4 version).

The project started as a learning project with a practical goal: build a complete step-by-step prover on hardware an individual can rent, and find out which parts of the standard recipe matter at that scale. It ended as a small empirical study, because the first RL run worked but left open which of its parts had mattered. This report covers both halves.

\textbf{Why compare expert iteration and step-level RL.} The same choice arises wherever a model is trained on its own attempts at a task whose outcome can be checked, from code that must pass tests to mathematics with verifiable answers. Expert iteration keeps only the successful attempts and imitates them: it is simple and stable, but it learns nothing from failures. Step-level reinforcement learning scores individual steps, so a failed attempt still shows which of its steps helped, but per-step rewards are proxies that a policy can learn to exploit~\citep{krakovna2020specgaming,skalse2022rewardhacking}. Which of the two gives more for the same compute is not settled: for mathematical reasoning, rejection-sampling fine-tuning has matched GRPO in some comparisons~\citep{xiong2025minimalist} and fallen behind in others~\citep{shao2024deepseekmath}. Formal proving is a good place to measure it. The final check is exact, and a search tree shows, in hindsight, which steps lay on a verified proof, so step-level rewards can be computed without a learned reward model. What we find about matched budgets, reward shortcuts and cheap proxy evaluations is not specific to Lean.

\begin{figure}[htbp]
\centering
\includegraphics[width=1.0\linewidth]{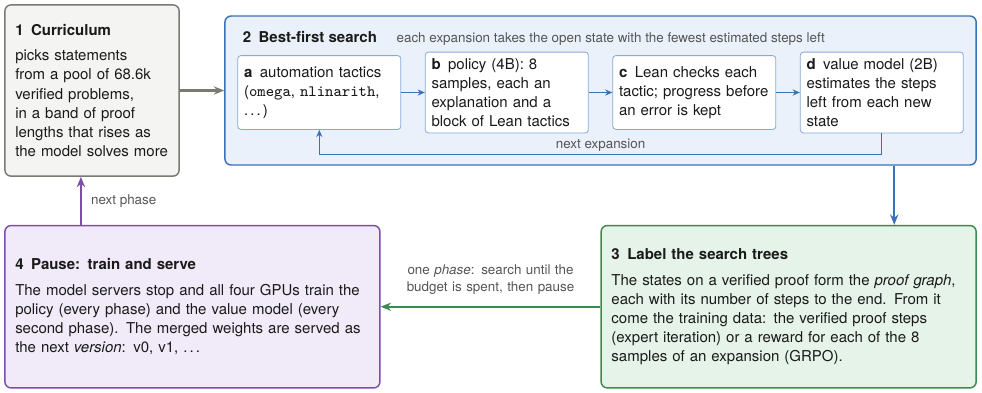}
\caption{The training loop. Each phase, the curriculum picks statements (1) and the best-first search tries to prove them (2): every expansion runs automation tactics, eight policy samples and Lean's checks, and the value model scores the new states. The finished search trees are labelled with the proof graph and turned into training data (3). At the pause the policy, and every second phase the value model, is trained and served as the next version (4). A phase lasts until its search budget is spent: wall-clock time in the first run, 12M generated tokens in the follow-up study.}
\label{fig:system}
\end{figure}

\textbf{What we built.} Starting from a pretrained model (Qwen3.5-4B~\citep{qwen2026qwen35}), we fine-tuned a low-rank adapter (LoRA~\citep{hu2022lora}) so that the model sees a proof state (the goals and assumptions Lean displays) and writes a short explanation followed by a block of Lean tactics, the commands that change that state (the \emph{policy}). A second, 2B model (the \emph{value model}) estimates how many steps remain from a proof state. A best-first search combines the two: it repeatedly expands the open proof state that the value model rates closest to a proof (Figure~\ref{fig:system}). Around them we built a pool of 68.6k verified training problems, a curriculum, an evaluation suite and a closed loop that searches, trains on its own search trees and searches again, with training and serving sharing four consumer GPUs. The first RL run raised the share of 2,000 held-out pool problems the system proves from 36\% (the starting system, 714.5 on average over two evaluations) to 62\% (1,236).

\textbf{What we found.} The follow-up study trained several \emph{arms} (variants of the loop that differ in how the policy is updated) for the same number of generated search tokens and compared them on 2,000 held-out problems (Figure~\ref{fig:main_result}):

\begin{enumerate}
\item \textbf{Expert iteration and GRPO finished close.} At the full budget, fine-tuning on the model's own verified proofs (expert iteration~\citep{anthony2017exit,polu2023curriculum}) solved 1,049 problems; the best GRPO~\citep{shao2024deepseekmath} reward design solved 1,059 (difference +0.5 points, 95\% interval −1.4 to +2.4) and the two combined 1,036 (−0.7, −2.5 to +1.3). At half the budget the GRPO design was ahead by 3.5 points (+1.7 to +5.3), and it remained ahead when the search may expand only the starting state.
\item \textbf{The value model mattered.} Swapping in the first run's final value model raised the solve rate by 7.6-8.0 points with either policy held fixed, roughly 30\% of that run's gain.
\item \textbf{Step-by-step rewards shaped unwanted habits.} Per-tactic credit paid for unproved claims and for blocks that failed after making progress. A reward that paid every successful block the same gave no credit for covering more of the proof, and that policy rarely finished a proof in one expansion. Paying each block its share of the remaining proof fixed that, but bare claims became more common again.
\item \textbf{A cheap evaluation misranked the variants.} The quick test run during training rated a variant that wrote short valid steps above one that proved far more problems, and some decisions about which variants to continue rested on it.
\item \textbf{Gains transfer only partly.} The best arms gained 16-17 points on held-out problems from the training distribution and about 6 on miniF2F-valid~\citep{zheng2022minif2f}, a public benchmark of 244 competition problems.
\end{enumerate}

All of these come from single training runs and should be read with the differences between arms (Section 6.2) and the limitations in Section 8.

\textbf{Use of AI coding agents.} The author designed the system and the study, decided what to run and how to read each result, and reviewed the analyses. AI coding agents (Claude Code) were used as tools for implementation, analysis runs, summaries, implementation reviews and machine operation. Appendix D describes this division of work.

\section{Background and related work}

\textbf{Language-model theorem provers.} GPT-f~\citep{polu2020gptf} introduced language-model-guided proof search in a formal system: the model proposes one proof step at a time, and a search explores the resulting proof states. Polu et al.~\citep{polu2023curriculum} added expert iteration: repeatedly search, keep the proofs found, fine-tune on them and search again, with a curriculum of statements of increasing difficulty. HyperTree Proof Search~\citep{lample2022htps} combined a policy and a learned critic in an AlphaZero-like~\citep{silver2018alphazero} search. The closest precedent to our system is InternLM2.5-StepProver~\citep{wu2024internlm25stepprover}, which also combines tactic-level search, a learned critic and expert iteration; BFS-Prover~\citep{xin2025bfsprover} is a contrasting design that argues best-first search can do without a value function. A second line of work mainly generates whole proofs and samples many, adding tree search or subgoal decomposition on top: DeepSeek-Prover V1 to V2~\citep{xin2024deepseekprover,xin2025deepseekproverv15,ren2025deepseekproverv2}, Goedel-Prover~\citep{lin2025goedelprover,lin2025goedelproverv2}, Kimina-Prover~\citep{wang2025kiminaprover} and Leanabell-Prover~\citep{zhang2025leanabellprover}; AlphaProof~\citep{deepmind2024alphaproofblog,hubert2025alphaproof} reached olympiad level with RL at very large scale. These systems report miniF2F-test results under their own budgets and Lean versions, which we do not compare against: our numbers are on miniF2F-valid only, at one rented machine's scale.

\textbf{Training signals.} Expert iteration~\citep{anthony2017exit} and its language-model forms, such as STaR~\citep{zelikman2022star}, ReST-EM~\citep{singh2024restem} and rejection-sampling fine-tuning (RAFT)~\citep{dong2023raft}, train only on successful outputs. Policy-gradient methods such as PPO~\citep{schulman2017ppo} and GRPO~\citep{shao2024deepseekmath} also push down unsuccessful outputs. GRPO samples a group of outputs for the same input and uses each output's reward relative to the group as its advantage, without a learned critic; our variant subtracts the group mean and does not divide by the group's standard deviation. Process supervision~\citep{lightman2024verify} trains reward models on individual steps rather than final answers. Yue et al.~\citep{yue2025rlvr} find that RL with verifiable rewards mostly sharpens what the base model can already do, and Xiong et al.~\citep{xiong2025minimalist} that plain rejection-sampling fine-tuning is competitive with GRPO for mathematical reasoning; DeepSeekMath's own comparison, by contrast, has GRPO ahead of online rejection-sampling fine-tuning~\citep{shao2024deepseekmath}. Our single-run comparison in formal proving is closer to the first two.

\textbf{Reward hacking.} When a reward is a proxy for the real goal, an optimizer can raise the proxy without reaching the goal~\citep{krakovna2020specgaming,skalse2022rewardhacking}. Formal proving makes the final reward exact, but any per-step shaping reintroduces a proxy; Section 6.5 shows what our policy did with it.

\textbf{Data and tools.} Our supervised training proofs are public, mostly machine-generated proofs from prover corpora: largely STP's~\citep{dong2025stp} and Goedel-Prover's proofs of Lean Workbook~\citep{ying2024leanworkbook} statements, DeepSeek-Prover-V1's released proofs~\citep{xin2024deepseekprover}, Leanabell-Prover's data~\citep{zhang2025leanabellprover} and Kimina-Prover's~\citep{wang2025kiminaprover} proofs of NuminaMath~\citep{li2024numinamath} statements. The statement pool comes from the supervised data released with Goedel-Prover-V2~\citep{lin2025goedelproverv2} and Leanabell-Prover. We tried LeanDojo's ReProver retriever~\citep{yang2023leandojo} for premise retrieval, served models with vLLM~\citep{kwon2023vllm} and used McNemar's test~\citep{mcnemar1947} for paired comparisons.

\section{The system}

\subsection{Proofs in Lean}

A Lean \emph{statement} is a theorem to prove. A \emph{proof state} lists the \emph{goals} still to be shown, each with the hypotheses available. A \emph{tactic} transforms a proof state into a new one, for example \texttt{intro h} (assume the premise and call it \texttt{h}) or \texttt{omega} (decide a linear arithmetic goal over integers). A proof is a sequence of tactics that leaves no goals; Lean checks each one. The tactic \texttt{have h : <claim>} states an intermediate claim. Written \emph{bare}, without a proof attached, it adds the claim as a new goal that later tactics must prove. That is normal style (the proof in Appendix A uses it), but a claim that is opened and never proved is where several of the habits in Section 6.5 come from.

\subsection{Components}

\textbf{Checker.} Lean runs as an interactive server, which lets the search return to any earlier proof state without replaying the proof. Every reported proof passed a check of the whole theorem, and tactics that close a goal without proving it, such as \texttt{sorry}, are rejected.

\textbf{Policy.} Qwen3.5-4B with a LoRA adapter. Given the current goals, it writes a short explanation of its plan (``powers of 2 modulo 7 cycle through 1, 2, 4'') followed by a block of one or more Lean tactics. We sample 8 such completions at temperature 0.8.

\textbf{Value model.} A separate Qwen3.5-2B LoRA reads a proof state and predicts how many steps remain, as a distribution over 1 to 7, 8 or more, and ``dead'' (no proof reachable from here). It was first trained on 134k states from public prover proofs replayed step by step in Lean (\emph{traced}), each labelled with the remaining length of that proof (an upper bound on the steps really needed); in the loop it is retrained on the search's own trees, where ``dead'' marks expanded states from which no proof in the tree is reachable (Section 3.3). Its expected value ranks the open states for the search.

\textbf{Search.} One \emph{expansion} takes the most promising open proof state, tries a handful of cheap automation tactics (such as \texttt{omega}, \texttt{nlinarith} and \texttt{simp\_all}), then asks the policy for 8 blocks. Lean runs each block one tactic at a time; if a later tactic fails, the state after the last successful one is still kept, so partial progress is not lost. The most promising state is the one with the lowest estimated remaining steps plus a small depth penalty. A statement is proved when a branch closes all goals. Training searches get 32 expansions; evaluations 16 or 64.

\textbf{Statements and curriculum.} Training statements come from a pool of 68.6k public competition-style statements that our Lean setup verifies and automation alone does not close; each comes with a known proof from its source corpus. Statements whose proofs we used for supervised training were excluded, and the pool was checked for overlap with miniF2F. A curriculum feeds statements from a difficulty \emph{band}: after each group of attempts, the band rises when the model solved at least half of them and falls when it solved under 30\%. In the follow-up study, difficulty is the length of the shortest known proof in characters.

\textbf{The training loop.} One loop iteration, a \emph{phase}, runs searches until its budget is spent (wall-clock time in the first run, 12M generated tokens in the follow-up study). Each finished search tree is labelled: the states from which a verified proof in the tree can be reached, each with the fewest tactics to it, form the \emph{proof graph}, and the policy's training signal is computed from it (Section 3.3). At the end of the phase the loop \emph{pauses}: the model servers stop, all four GPUs train the policy (and every second phase the value model), and the servers return with the new weights as a new model \emph{version}. Versions are numbered from \emph{v0}, the starting policy and value model; \emph{v35} is the first RL run's final version. Figure~\ref{fig:system} shows the whole cycle.

\begin{figure}[htbp]
\centering
\includegraphics[width=1.0\linewidth]{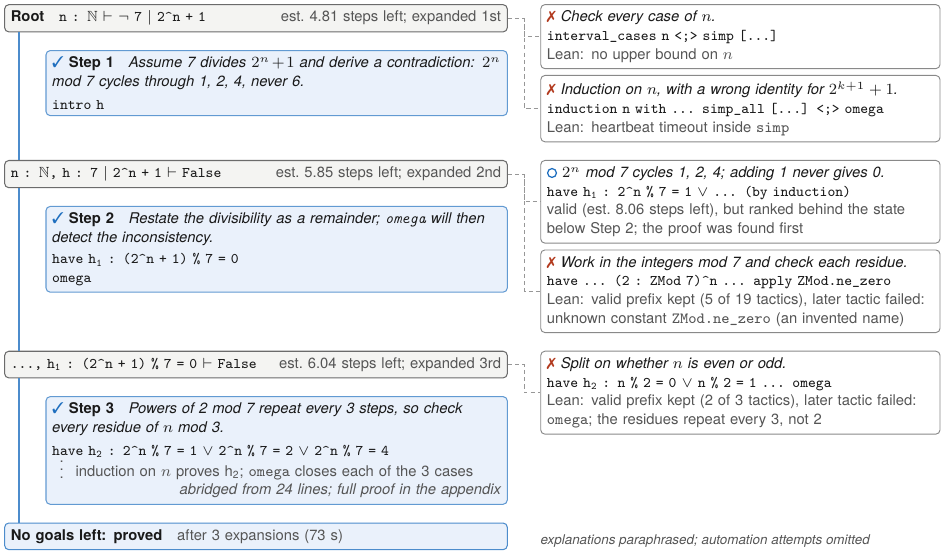}
\caption{A search that found a proof of IMO 1964 Problem 1b (``2\textasciicircum{}n + 1 is never divisible by 7''), by the final expert-iteration model of Section 6. Left: the three expansions on the proof path, each with the value model's estimate of the steps left, a paraphrased explanation and the tactic block. In Step 2 \texttt{omega} proves the remainder claim and leaves \texttt{False} to show; in Step 3 the explanation proposes cases on n mod 3, while the block proves the possible residues of 2\textasciicircum{}n mod 7 by induction and then checks each (abridged; the complete proof is in Appendix A). Right: five of the other samples, with automation attempts omitted. The estimated distance increased along the successful path, and the search still found the proof in three expansions. The starting model did not prove this problem within 64 expansions.}
\label{fig:proof_example}
\end{figure}

\subsection{Proof graph, rewards and objectives}

\textbf{Search tree and proof graph.} A node of the search tree is a proof state \(s\), the list of all open goals. An expansion at node \(n\) samples blocks \(b = (t_1, \dots, t_m)\). Lean runs each block one tactic at a time, and its edge leads to the state \(s'\) after the longest valid prefix of \(k\) tactics; we give the edge weight \(k\). An edge is \emph{forward} unless the block fails at its first tactic, ends in the node itself or an ancestor, or claims a proof that does not verify. With \(P\) the set of verified proofs in the tree, the distance of a state to the end is \[d(s) = \min_{p \in P} \operatorname{dist}(s, p),\] the fewest tactics along forward edges from \(s\) to any verified proof, and \(d(s) = \infty\) if there is none. The \emph{proof graph} \(G^*\) is the set of states with \(d(s) < \infty\), including the intermediate states of blocks that end on it. A tactic \(t_i\) of a block sampled at \(n\) whose state \(s_i\) lies on \(G^*\) gains \(\Delta_i = d(n) - d(s_i)\) steps; a block gains \(\Delta = \Delta_m\).

\textbf{Value model and search.} The value model predicts a distribution \(p(s)\) over the classes \(1, \dots, 7\), 8+ and dead. In the loop it is trained on the expanded states of each tree: a state on \(G^*\) gets a narrow distribution around \(d(s)\) (a normal with standard deviation 0.5, discretised onto the classes), and an expanded state off \(G^*\) gets ``dead''. The search expands the open state with the lowest \[f(s) = \sum_c p_c(s)\, v_c + 0.25 \cdot \operatorname{depth}(s), \qquad v = (1, \dots, 7, 12, 16),\] where 8+ counts as 12 steps, dead as 16, and \(\operatorname{depth}\) is the number of search-tree levels above \(s\).

\textbf{Groups and advantages.} A GRPO group is the set of samples drawn at one expanded node on \(G^*\) of a solved tree, normally eight; identical samples are merged and weighted by their count. A sample \(j\) with reward \(r_j\) gets the advantage \(A_j = r_j - \bar r\), its reward minus the group mean, without dividing by the standard deviation. Except in arm A, every token of the sample gets the same advantage.

\textbf{Rewards.} A block is \emph{clean} if its edge is forward, none of its tactics fails, returns to an earlier state, only restates known hypotheses or leaves an invented claim unproved, and its last tactic does not open a new claim. The step-level rewards of Section 6 are \[r_B = \mathbf{1}[\text{forward} \wedge \exists\, i \le k : s_i \in G^*], \qquad r_V = \mathbf{1}[\text{clean} \wedge s_m \in G^* \wedge \Delta > 0], \qquad r_F = r_V \cdot \frac{\Delta}{d(n)}.\] A clean block whose last state the search knows too little about to label is left out of V's and F's groups. The per-tactic reward of the first run and arm A scores each tactic by where it lands, \[R(t_i) = \begin{cases} \max(0.85 + 0.2\,\Delta_i,\ 0) + 0.015\, c_i & s_i \in G^*,\\ -0.075 & s_i \notin G^* \text{ or unlabelled},\\ -0.15 & t_i \text{ wasted,}\end{cases}\] where \(c_i\) is the number of goals the tactic closes and a \emph{wasted} tactic fails, makes no progress, only restates known hypotheses or leaves an invented claim unproved. This is the version after the first run's reward fix (Section 5). Credit is then assigned within the block: the first tactic that reaches a labelled state (the \emph{anchor}) gets \(R\) minus the group's mean anchor reward, each later tactic gets its change in \(R\) over the previous labelled state (\(-0.1\) if it is wasted), and the explanation tokens get the block's total \(S\) minus the group's mean \(S\).

\textbf{Policy objective.} GRPO minimises, over a batch \(B\) of sampled sequences with token advantages \(A_{it}\), \[\mathcal{L}(\theta) = \frac{1}{256\,|B|} \sum_{i \in B} \sum_t \Big[ -\min\big(\rho_{it} A_{it},\ \operatorname{clip}(\rho_{it}, 0.8, 1.28)\, A_{it}\big) + \beta\, k_3(\pi_\theta, \pi_{\text{ref}})_{it} \Big] + 0.1\, \mathcal{L}_{\text{replay}},\] where \(\rho_{it}\) is the probability ratio of token \(t\) under the current policy and the policy at the start of the phase, \(k_3\) is a per-token estimate of the KL divergence to a reference policy (v0 in the follow-up study, \(\beta = 0.01\)), and \(\mathcal{L}_{\text{replay}}\) is the negative log-likelihood of supervised Lean and maths examples. The sum is normalised by a fixed 256 tokens per sequence.

\textbf{Expert iteration objective.} Arm C fine-tunes on the blocks of the last four phases' searches in which every tactic lies on \(G^*\) and gains exactly one step (\(d(s_i) = d(n) - i\)) and no claim is left open, at most two per state. It minimises the negative log-likelihood of each kept completion \(y\) (explanation and block, as sampled) given its proof state \(x\), \[\mathcal{L}_{\text{EI}}(\theta) = -\frac{1}{N} \sum_{(x, y)} \sum_t \log \pi_\theta(y_t \mid x, y_{<t}),\] with Lean and maths replay making up 30\% and 10\% of the training tokens.

\subsection{How we evaluate}

\begin{itemize}
\item \textbf{The benchmark}: 2,000 pool problems held out of all training searches, including every statement the first run searched. They are stratified into seven groups by the length of their shortest known proof, and each is searched with 16 expansions; the measure is the number proved. The first RL run used an earlier set of 501 problems (the \emph{pilot benchmark}); results on the two are not comparable.
\item \textbf{The state test}: 512 intermediate states from held-out traced proofs, one expansion each. It measures the share of samples whose whole block runs (\emph{valid}) and the share that close the goal or reach a later state of the reference proof (\emph{success}). It takes about six minutes and ran at every pause.
\item \textbf{miniF2F-valid}: 244 public competition problems, 64 expansions; outside the training distribution, so it measures transfer.
\end{itemize}

Paired comparisons on the same statements report the difference in points with a 95\% interval from a bootstrap that resamples statements within the length groups, and an exact McNemar p-value. These intervals describe the uncertainty of one evaluation of two fixed checkpoints; they do not cover how much a result would change if a model were trained again. Results on the benchmark describe its chosen mix of proof lengths. The benchmark was never trained on, but during the follow-up study its results informed which experiments came next, including the designs of arms F and D (Section 6).

\section{The supervised stages}

The supervised stages built the prover that the RL stages start from, and settled three design choices: fine-tuning on traced proofs, a value model to order the search, and short visible explanations before each tactic block. The statement pool did not exist yet, so these stages were measured on miniF2F-valid (Table~\ref{tab:1}).

\begin{table}[htbp]
\centering\small
\caption{miniF2F-valid, problems solved of 244. Rows differ in model, samples per expansion and token budget; only the comparisons in the last column are strict (paired, same expansion budget and servers).}
\label{tab:1}
\begin{tabularx}{\linewidth}{LLLL}
\toprule
\textbf{Stage} & \textbf{Samples per expansion} & \textbf{Solved} & \textbf{Paired comparison} \\
\midrule
Automation tactics only, no model & – & 79 &  \\
Qwen3.5-2B, few-shot prompting & 16 & 115 &  \\
2B after supervised fine-tuning on traced proofs & 16 & 148 & vs previous row: 36 new, 3 lost \\
2B with the value model ordering the search & 16 & 157 & vs previous row: 12 new, 3 lost, p ≈ 0.035 \\
4B student, without explanations & 16 & 157 &  \\
4B student, with short explanations & 16 & 171 & vs the row above: 18 new, 4 lost, at about 10x the tokens \\
4B student that keeps general maths ability & 16 & 166 &  \\
v0: that student adapted to the search's proof format & 8 & 160 &  \\
\bottomrule
\end{tabularx}
\end{table}

\textbf{Supervised fine-tuning.} We traced public proofs from seven prover corpora step by step in our Lean environment, which gave about 409k training steps. Fine-tuning the 2B model on 285k of them raised miniF2F-valid from 115 to 148.

\textbf{Value model.} Ordering the search by the value model's estimate instead of the policy's likelihood added 9 problems (12 new, 3 lost) and cut Lean time by 21\%.

\textbf{Visible explanations.} We distilled short explanations from a larger teacher model into a 4B student. With explanations the student solved 171 problems against 157 without, but generated about ten times the tokens. A second student trained to keep the base model's general mathematics ability solved 166. Hidden ``thinking'' did not pay at equal tokens. The effect of moving from 2B to 4B on its own was never measured.

\textbf{Dropped directions.} Premise retrieval found only 16\% of the needed library lemmas in its top 8 on competition problems, and only 39\% of competition steps use a library theorem at all, so we dropped it. An early expert-iteration loop on the 2B model stayed within noise over nine phases.

The loop's starting model v0 is the second 4B student, fine-tuned once more on proofs rewritten into the flat step-by-step form the search produces. With 8 samples per expansion it solves 160 problems at less than half of the first student's tokens.

\section{The first reinforcement-learning run}

\begin{figure}[htbp]
\centering
\includegraphics[width=0.75\linewidth]{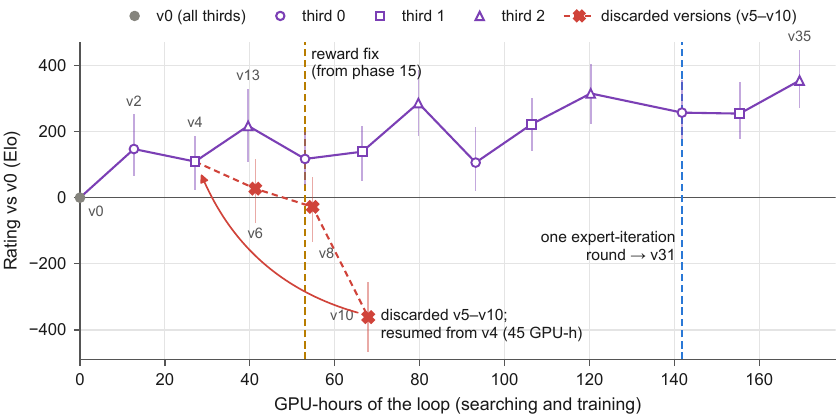}
\caption{The first run's rating against v0 in Elo (95\% intervals), checkpoint by checkpoint, against GPU-hours of the loop (searching and training). The discarded versions of phases 5-10 (red, dashed) are placed along their own branch from v4; the hours of the kept versions exclude that branch. The +289 Elo in the text comes from a separate pooled evaluation, not from the last plotted point.}
\label{fig:first_run}
\end{figure}

The first RL run trained v0 in the closed loop for 30 phases on one rented node with four RTX 3090 GPUs, for about \$75. It used the search tree as fine-grained feedback: GRPO with the per-tactic reward of Section 3.3, which credits each tactic by the steps it gained toward a verified proof, plus a small replay of supervised data. Searches that found no proof gave no policy training groups, so 82-85\% of all policy expansions were never used for policy training. The pilot benchmark was evaluated in rotating thirds, so ratings across checkpoints are reported in Elo from a pooled fit (Figure~\ref{fig:first_run}). After two phases, one third of the pilot benchmark had gained 11.6 points.

\begin{figure}[htbp]
\centering
\includegraphics[width=1.0\linewidth]{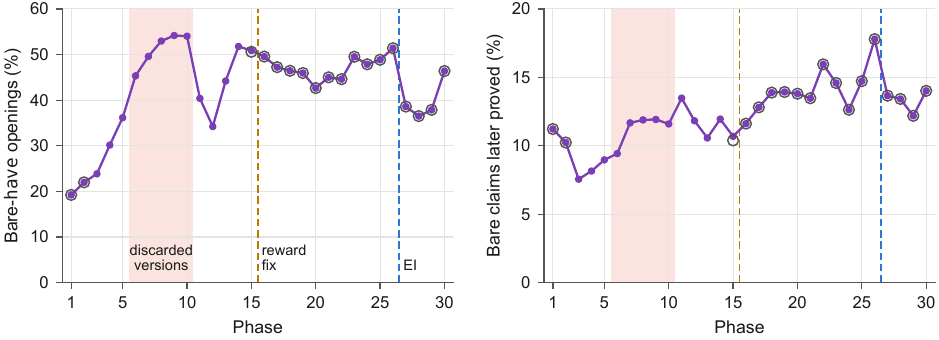}
\caption{Habits in the first run's training searches, recomputed from the published search trees for every phase (open circles: the values the run logged itself, where it logged them). Left: blocks opening with a bare \texttt{have}; right: bare claims that the same tree later proves. Shaded: phases sampled by the discarded versions. Dashed lines: the first phase sampled after the reward fix, and the first after the expert-iteration round (EI).}
\label{fig:first_run_habits}
\end{figure}

\textbf{Reward hacking.} Nothing kept the policy close to the starting model, and it learned that a block opening with an unproved claim earned progress credit, or at worst nothing, while a block that tried to close the goal and failed cost −0.15. In the training searches the share of blocks opening with a bare claim rose from 19\% to 54\% within nine phases (Figure~\ref{fig:first_run_habits}), some of them trivial filler such as \texttt{0 < 1}, and on one third of the pilot benchmark solves fell from 92 to 43. We discarded the versions trained in phases 5-10 and resumed from v4 with a KL penalty toward the starting model, a lower learning rate and a share of easier statements. From phase 15 a reward fix, replayed offline on recorded trees first, penalized unproved claims, counted trivial claims as wasted steps and scored states that led nowhere slightly negative. The fix did not remove the habit: bare-claim openings stayed at 43-51\%. GRPO then moved the policy slowly (about +3 points over 50 GPU-hours), so we fine-tuned once on the loop's own verified proof blocks from phases 15-25; this expert-iteration round brought bare-claim openings down only briefly, to 37-39\%, before they rose to 46\% by phase 30.

\textbf{Results.} On the follow-up study's 2,000-problem benchmark, the final system (v35's policy and value model) solves 26.1 points more than v0 (61.8\% against 35.7\%, interval +24.2 to +28.1; Section 6.4). On the pilot benchmark, a final pooled evaluation puts the gain at +289 Elo (+248 to +340).

\textbf{What it left open.} The run had no controls: per-step reward was never compared with other rewards, nor GRPO with expert iteration at a matched budget. The value model's contribution was never measured inside the loop. The expert-iteration round came after GRPO, not beside it, and its gain in the final ratings also contains GRPO phases before and after it. The follow-up study was designed to answer these questions.

\section{The matched-budget follow-up study}

\subsection{How we measured}

The follow-up study ran in November 2026 on rented nodes with four RTX 3090 GPUs, for about \$200 of rental. The primary evaluation is the 2,000-problem benchmark of Section 3.4. To see how much one evaluation varies, we evaluated v0 twice: the runs solved 713 and 716 problems (mean 714.5) and disagreed on 303 of the 2,000, which the paired interval absorbs (difference −0.1 points, −1.8 to +1.6). A benchmark run was accepted only if fewer than 1\% of its searches (5\% on miniF2F) hit the wall-clock limit.

Before the arms, we checked whether the policy should write explanations at all. In a separate comparison with a fixed cap on generated tokens per problem (a setting that differs from the benchmark's, so its numbers are not comparable with the others), v0 without explanations solved 4.9 points more problems (+2.9 to +6.7). Per hour of machine time the order reversed: with explanations the system solved 193 problems per hour, without them 121. Without explanations each sample is short and the search spends its time in Lean: the CPUs were nearly saturated checking tactics, the GPUs idled about 30\% of the time, and a run took 1.8 times as long. Since machine time, not tokens, was the binding budget, all arms sample with explanations.

\subsection{The arms}

Each \emph{arm} is a variant of the loop that started from v0 and differed in how the policy is updated. The arms were matched on generated search tokens: 16 phases of 12M generated tokens (192M in total), credited from completed training searches. All arms used the same statement pool, curriculum rule, search settings and servers, and each retrained its own value model every second phase on its own trees. Checkpoints are named by arm and phase: C16 is arm C's policy and value model after 16 phases. The policy updates (Section 3.3 gives the exact definitions):

\begin{itemize}
\item \textbf{C, expert iteration.} At every phase, fine-tune on the blocks from the last four phases' searches that follow a shortest route along the proof graph, one step per tactic, with no claim left open.
\item \textbf{A, per-tactic GRPO.} The first run's per-tactic reward \(R\), with two fixes for the unproved claims it had been paid for (a claim that opens a new goal earns no progress, and an invented claim left open costs more), and a cap: in any block with a wasted tactic, the explanation's advantage is at most zero.
\item \textbf{B, on-proof GRPO.} \(r_B\): a sample scores 1 if any state its tactics reached lies on the proof graph, even when a later tactic fails, and 0 otherwise. This is still a hindsight label from the search, not a plain ``problem proved'' reward; a plain outcome reward was not tested.
\item \textbf{V, verified progress.} \(r_V\): a clean block whose last state is on the proof graph and closer to a proof scores 1; everything else scores 0, including blocks that make progress and then fail. Clean blocks ending in a state the search knows too little about are left out (6-30\% of samples per phase).
\item \textbf{F, progress fraction.} \(r_F\): as V, but a clean block scores the share of the remaining proof it covers: a block that closes the goal scores 1, one step of a five-step remainder 0.2.
\item \textbf{D, combined.} At every phase, F's GRPO update followed by C's fine-tuning round, published together.
\end{itemize}

A \emph{screen} is an 8-phase run judged mainly on the state test, with \emph{guards} on habits in its training searches (such as the share of blocks opening with a bare claim), used to decide whether a design was worth running to 16 phases.

Besides the policy update, the arms differed in ways that matter for reading the results (details in Appendix C, Table~\ref{tab:4} and 5). Learning rates, schedules and training data differed: C fine-tuned at 5e-5 on deduplicated verified proofs, the GRPO arms trained on the current phase's scored samples, and only C's rate was never tuned in its own setting. A ran at 5e-5 to match C, although the learning-rate test had tied with 2e-5 and its rule favoured the lower rate; its step per phase was then about three times C's, while C and F took steps of similar size. B and A at 2e-5 were stopped after their screens. V failed its screen narrowly and was extended to 16 phases after we had seen the screen. F's extension was planned before its screen, and D was defined after F's result. A's run is its third attempt; the first two were stopped for the habits described in Section 6.5. In every arm, searches still running at a phase's end continue under the next version, so about 2.5M of each phase's 12M tokens come from the previous policy. The loop saved progress between phases; some failures required manual recovery.

\subsection{Main results}

\begin{figure}[htbp]
\centering
\includegraphics[width=0.8\linewidth]{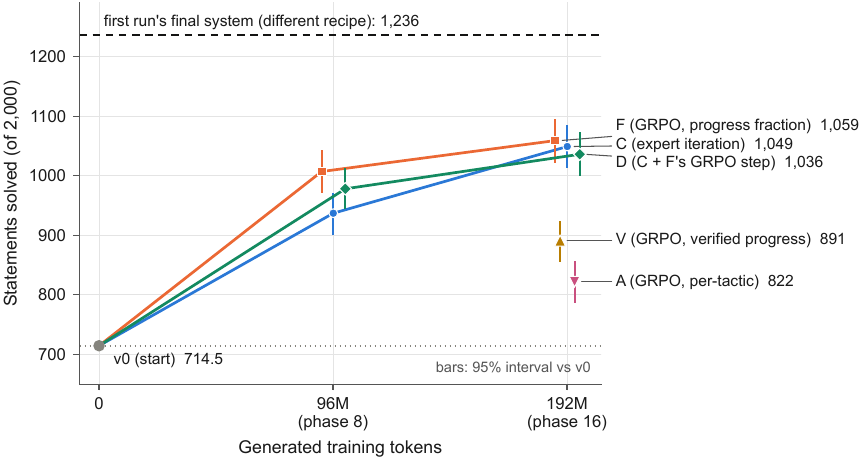}
\caption{Benchmark solves against generated training tokens. Error bars are paired 95\% intervals against v0; at the same budget, F and D are drawn slightly left and right of C. V and A were evaluated only at phase 16 and are shown as end points. The dashed line marks v35, the first run's final system, which used a different recipe and about 1.8 times the tokens.}
\label{fig:main_result}
\end{figure}

\begin{figure}[htbp]
\centering
\includegraphics[width=0.7\linewidth]{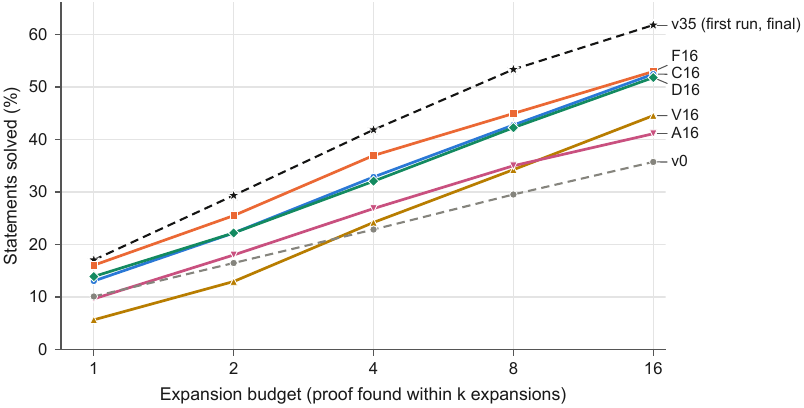}
\caption{Share of the 2,000 benchmark problems solved within 1, 2, 4, 8 and 16 expansions, for the phase-16 checkpoints, v0 and v35.}
\label{fig:within_k}
\end{figure}

At phase 16, C, F and D differ by at most 1.2 points (Table~\ref{tab:2}, Figure~\ref{fig:main_result}). The path there differed. At phase 8, F was 3.5 points ahead of C (+1.7 to +5.3, p = 0.0003) and D 2.1 points ahead (+0.3 to +3.9); both leads were gone by phase 16 (F8 is a checkpoint of its screen, C8 and D8 of continuous runs). F's policy solves 16.1\% of problems in its first expansion against C's 13.1\%, and leads C by 2-4 points at every budget up to 8 expansions before the two meet at 16 (Figure~\ref{fig:within_k}). F generated slightly more tokens per benchmark problem (17,665 against 16,861). So the best GRPO design was ahead at half the budget and wrote longer blocks that more often finished a proof at once, and expert iteration had caught up by the full budget. One training run per arm cannot tell whether that phase-16 tie would hold in repeated runs.

\begin{table}[htbp]
\centering\footnotesize\setlength{\tabcolsep}{4pt}
\caption{Benchmark, solved of 2,000 (16 expansions). Each policy runs with its own value model, so each row compares a policy-plus-value system. ``Solved in the first expansion'' counts problems proved before the value model ranks anything (the automation sweep plus the policy's eight samples at the root), so it compares the policies; it favours policies that write long blocks and varies by about a point between runs (the same v35 policy scored 18.0\% and 17.1\%). One training run per arm; B and A at 2e-5 were screened on the state test only and have no benchmark result.}
\label{tab:2}
\begin{tabularx}{\linewidth}{LLLLLL}
\toprule
\textbf{Arm} & \textbf{Phase 8 (96M tokens)} & \textbf{Phase 16 (192M tokens)} & \textbf{vs v0, points [95\%]} & \textbf{vs C at 16, points [95\%]} & \textbf{Solved in the first expansion} \\
\midrule
C, expert iteration & 937 & 1,049 & +16.7 [+15.0, +18.5] &  & 13.1\% \\
F, progress fraction & 1,007 & 1,059 & +17.2 [+15.4, +18.9] & +0.5 [−1.4, +2.4] & 16.1\% \\
D, C + F's GRPO & 978 & 1,036 & +16.1 [+14.3, +17.9] & −0.7 [−2.5, +1.3] & 13.9\% \\
V, verified progress & not evaluated & 891 & +8.8 [+7.1, +10.4] & −7.9 [−9.8, −5.9] & 5.7\% \\
A, per-tactic & not evaluated & 822 & +5.4 [+3.7, +7.1] & −11.3 [−13.3, −9.3] & 9.7\% \\
v0, starting system &  & 714.5 &  &  & 10.1\% \\
v35, first run's final &  & 1,236 & +26.1 [+24.2, +28.1] &  & 17.1\% \\
\bottomrule
\end{tabularx}
\end{table}

\textbf{Does GRPO add anything to expert iteration?} D tested the combination: C's round at every phase plus F's GRPO step. At the full budget, D solved 0.7 points fewer problems than C (−2.5 to +1.3), so the comparison leaves the effect of adding GRPO unresolved; at phase 8, D was ahead of C. Two hypotheses could explain why the lead faded, neither tested: each phase's fine-tuning round may have overwritten part of the preceding GRPO step, and GRPO's KL penalty pulled toward v0 while the fine-tuning rounds moved D away from it quickly (D's KL to v0 reached 0.090 at phase 16, about four times F's 0.023). Evaluating D after each of its two updates, or running its GRPO step with the KL reference moved, would separate them.

Among the weaker arms, V and A ended 7.9 and 11.3 points behind C. F scored highest among the GRPO designs evaluated on the benchmark. Two selection effects pull in opposite directions: F's reward was designed after seeing three earlier designs fail, while C received almost no tuning; but B and the lower-rate A were dropped on the state test before any benchmark evaluation, so the field of GRPO designs was not chosen neutrally (Section 6.6). Appendix B breaks the gains down by proof length (Figure~\ref{fig:bands}).

\subsection{Where the first run's gain came from}

\begin{figure}[htbp]
\centering
\includegraphics[width=0.6\linewidth]{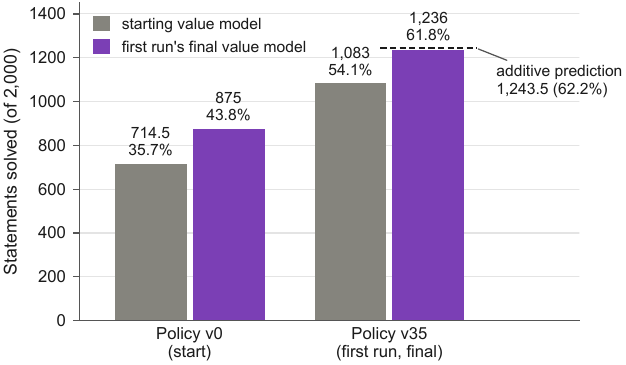}
\caption{The 2×2 swap on the 2,000-problem benchmark: each policy with the starting and with the first run's final value model. The dashed line is the prediction from adding the two single swaps.}
\label{fig:value_policy}
\end{figure}

We crossed the first run's starting and final policies with its starting and final value models (Figure~\ref{fig:value_policy}). With v0's value model, v0's policy solved 714.5 problems and v35's 1,083; with the final value model, 875 and 1,236. Swapping in the final value model adds 8.0 points with v0's policy and 7.6 with v35's; swapping in the final policy adds 18.4 and 18.1. The interaction is small on this benchmark: adding the two single effects predicts 62.2\%, and we measured 61.8\%. Of the whole +26.1-point gain (+24.2 to +28.1), the value swap accounts for about 30\% and the policy swap for about 70\%, under this search setup. This does not split credit for the training process, in which the policy and the value model shaped each other's data. The first write-up had credited the gain to the policy, and the value model's own benchmark inside the loop had stayed flat and missed it. Without any value model v0 solved 642, so even the starting value model adds 3.6 points. The split was not repeated on miniF2F.

\subsection{Shortcuts the rewards paid for}

The weaker arms did not fail at random; in each we found a habit that the reward paid for or tolerated. How much each habit, as opposed to the other differences between the arms (Section 6.2), caused the loss cannot be separated with one run per arm. Two habits recur: blocks that open with a claim they never prove, and \emph{failing tails}, blocks that make progress and then hit an error (Lean keeps the progress, so the block is partly credited).

\begin{figure}[htbp]
\centering
\includegraphics[width=1.0\linewidth]{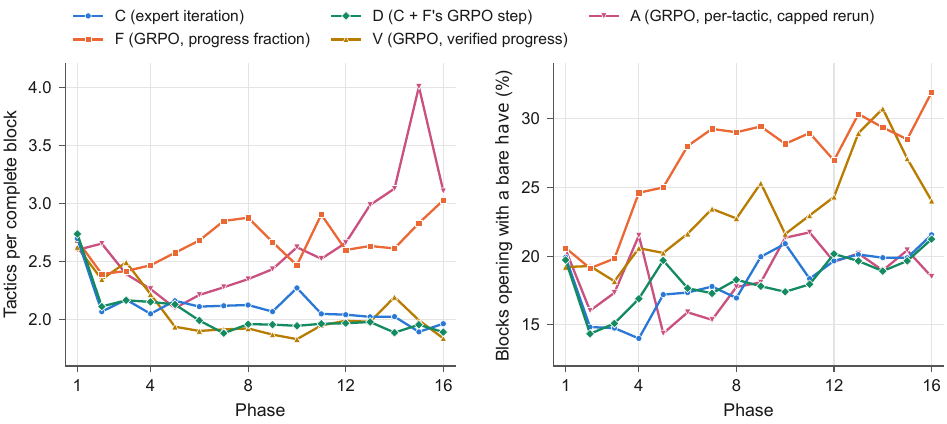}
\caption{Habits in each arm's training searches, per phase. Left: tactics per block, counting only blocks that ran to the end without error. Right: share of blocks opening with a bare \texttt{have}. A is the capped third attempt. Phase k measures samples from the version trained in phase k − 1, so phase 1 is v0 in every arm.}
\label{fig:habits}
\end{figure}

\begin{itemize}
\item \textbf{A: claims, then failing tails, then long blocks.} In A's first attempt, blocks opening with a bare \texttt{have} claim rose from 20.5\% to 32.4\% in six phases: every claim tactic earned its own progress step, so a block that stated several claims was paid per claim (+0.9 to +1.3 on the proof graph, against +0.3 for a direct tactic). After that was fixed, a replay showed that failing tails still earned about 85\% of a clean block's advantage, so the credit for their explanations was capped. The capped run (A in Table~\ref{tab:2}) peaked at phase 8 and slid back to v0's level on the state test as its blocks lengthened to about 3 tactics (4.0 at phase 15), against about 2 for C.
\item \textbf{A's step size.} Throughout, A's step per phase was about three times C's at the same learning rate, which alone could explain much of its drift.
\item \textbf{B: removing the shaping did not remove the habits.} B's failing tails (35-41\% of samples) and bare claims (27\%) grew faster than A's at the same lower learning rate.
\item \textbf{V: no credit for covering more.} A reward of 1 for any clean block ending closer to a proof pays a one-step block as much as a block covering the whole proof. V's policy rarely finished a proof at once: its first-expansion solve rate fell to 5.7\%, below v0's 10.1\% and C's 13.1\%. Its blocks shortened to about 1.9 tactics, but C's and D's shortened as much (Figure~\ref{fig:habits}), so block length alone does not separate V from expert iteration.
\item \textbf{F: longer blocks, earlier habits back.} Paying each block its share of the remaining proof lengthened the blocks F trained on to about 3.6-4.0 tactics; F was the only arm whose blocks in its searches did not shorten (2.5-3.0 tactics), and its first-expansion solve rate rose to 16.1\%. Together, the first-expansion rates and block lengths of V and F are the clearest evidence for a reward-driven mechanism. But bare-claim openings in F's training searches rose to 27-32\% (V's also rose, to as much as 31\%), and its failing tails were about twice V's at phase 8 and more later, although both rewards score such blocks 0. We cannot tell whether these habits cost F its early lead over C.
\end{itemize}

\subsection{When the state test misranked the arms}

The state test is the only evaluation cheap enough to run at every pause, and the screens' decision rules were built on it. It misranked the arms in both directions. At phase 16, F's valid rate on the state test was 57.9\% against V's 81.4\%, yet F solved 1,059 benchmark problems against V's 891. Over phases 10-16, V's success rate on the state test was 1.7 points above C's, yet V proved 7.9 points fewer benchmark problems. One hypothesis, at least for V: the state test starts from intermediate states, often a few steps from a proof, where a short valid step suffices, so it rewards the short blocks that make whole-problem search worse. A breakdown by distance from the end of the reference proof would test this.

The consequence for this study: the screens that dropped B and A at the lower learning rate used this test, so either might have done better on the benchmark than it suggested. The state test remains a useful diagnostic, but for GRPO arms it is not a safe gate; selection should use full search on held-out problems.

\begin{figure}[htbp]
\centering
\includegraphics[width=1.0\linewidth]{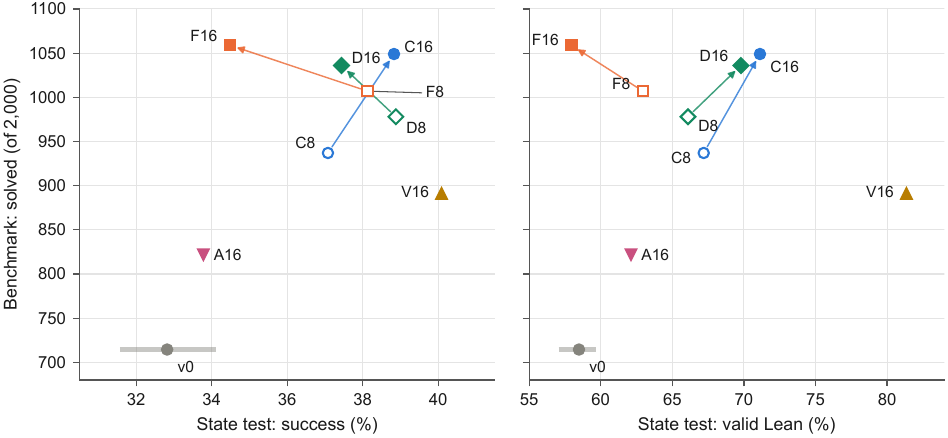}
\caption{The state test against the benchmark for each evaluated checkpoint. Left: state-test success rate; right: state-test valid rate; vertical axis: benchmark solves. Arrows go from phase 8 to phase 16 of the same arm; the grey bar spans v0's measurements in the five runs, a rough guide to the state test's run-to-run noise.}
\label{fig:proxy}
\end{figure}

\subsection{Are the curves still rising?}

The arms' gains slowed in the second half: C gained 11.1 points in phases 1-8 and 5.6 in phases 9-16; F 14.6 and 2.6; D 13.2 and 2.9. C's curriculum band was still rising at phase 16, from problems whose shortest known proof has 1,000 characters to 2,050, about 500 characters per eight phases in both halves; D's also kept rising (to 2,000), F's slowed after phase 8, and V's and A's stopped after phases 14 and 13 (Figure~\ref{fig:curriculum}, Appendix B). v35 still leads C by 9.3 points, but it was trained with a different recipe and about 1.8 times the tokens (344M without the discarded versions, 458M with them). Two checkpoints per arm are too few to say where the curves would end.

\subsection{Transfer to miniF2F}

To see how much of the gain carries over outside the training distribution, we ran the three best arms and a fresh v0 on miniF2F-valid (64 expansions per problem).

\begin{table}[htbp]
\centering\small
\caption{miniF2F-valid, solved of 244.}
\label{tab:3}
\begin{tabularx}{\linewidth}{LLL}
\toprule
\textbf{Run} & \textbf{Solved} & \textbf{vs v0, points [95\%]} \\
\midrule
v0 & 158 &  \\
C16 & 172 & +5.7 [+2.5, +9.0] \\
F16 & 174 & +6.6 [+3.7, +9.8] \\
D16 & 172 & +5.7 [+2.5, +9.0] \\
v35 (first run, earlier evaluation) & 170 &  \\
\bottomrule
\end{tabularx}
\end{table}

The three arms gained about 6 points here, against 16-17 points in distribution, and are within two problems of each other. v35 solved 170 in an earlier evaluation in the same setting (v0 then solved 160), so it cannot be ranked against the arms from these runs.

\section{Engineering lessons}

Many of the problems that cost time in the two RL stages were operational rather than in the learning method.

\begin{itemize}
\item \textbf{Lean, not the GPUs, often set the pace.} Checking tactics is CPU work, and it grew as proofs got longer: in the first run's later phases Lean needed more than twice the CPU time per expansion it had needed early on, and the GPUs generated a third fewer tokens. Without explanations the search became Lean-bound outright (Section 6.1). A time limit on single tactics fired often, so we replayed 300 of the cut tactics with a longer limit: none succeeded, and all but one of those that finished ended in the same state as before, so the limit cost time but did not change where the search went.
\item \textbf{Training and serving on the same GPUs needs careful handoffs.} Every pause stopped the model servers, trained, merged the adapters and brought the servers back; in the first run the pauses took about a sixth of the rented time. Precision mattered at the handoff: merging the adapter into bf16 weights for serving could hide small updates, so the served policy was not quite the trained one until the merge used fp16.
\item \textbf{Everything must resume.} Rented machines failed. The loop saved progress between phases, and the scripts that chained the experiments kept their state on disk; some failures still required manual recovery.
\item \textbf{Measure the evaluation's noise first.} Evaluating the baseline twice before any comparison showed how much a single evaluation varies (Section 6.1).
\end{itemize}

\section{Limitations}

\begin{itemize}
\item \textbf{One training run per arm.} The intervals cover evaluation noise for fixed checkpoints, not variation across training runs, so small differences between arms may not survive a second run.
\item \textbf{Matched on generated search tokens, not on everything else.} Learning rates, schedules, regularization, training data and step sizes differ between arms (Table~\ref{tab:4}); A's step was about three times C's, and C's learning rate was never tuned in its own setting. Training compute and wall-clock time also differ.
\item \textbf{Systems, not policies.} Each arm trains its own value model, so the 16-expansion results compare policy-plus-value systems; only the first-expansion column compares policies, and it has about a point of run-to-run noise. Running the arms' final policies with a common value model was planned but not done.
\item \textbf{The result depends on the stopping point.} At half the budget the F and D checkpoints were ahead of C, with intervals above zero; at the full budget they were not.
\item \textbf{Selection on a proxy.} Arms were screened with a test shown to misrank them (Section 6.6); B and A at the lower learning rate were never evaluated on the benchmark, V was extended after failing its screen, and no plain outcome reward was tested.
\item \textbf{One base model, one search algorithm and one pool}; the comparisons may not hold for whole-proof generation or larger models. We did not evaluate on miniF2F-test, so our numbers are not comparable with published results.
\end{itemize}

\section{Conclusions}

Working alone with a pretrained 4B model, a 2B value model and a best-first search on rented consumer GPUs, for about \$275 of rental in the two RL stages, we raised the share of held-out problems from the training distribution that the system proves from 36\% to 62\%. With the caveats of Section 8, the matched-budget study found:

\begin{itemize}
\item At the full budget, expert iteration and the best GRPO design we built solved nearly the same number of problems. Adding F's GRPO step to expert iteration solved 0.7 points fewer (−2.5 to +1.3), which leaves the effect of adding GRPO unresolved. The GRPO design was ahead at half the budget and made a policy that more often finished a proof in its first expansion.
\item Swapping in the first run's final value model accounted for roughly 30\% of that run's gain.
\item Each step-by-step reward we tested favoured an unwanted habit: per-tactic credit paid for unproved claims and failing tails, a flat reward for any successful block gave no credit for covering more of a proof, and the fix for that brought bare claims back.
\item A cheap proxy evaluation misranked the arms; RL variants should be judged, and selected, on the full task.
\item Gains on the training distribution carried over to miniF2F only partly.
\end{itemize}

If we continued, we would train each recipe more than once, evaluate all arms with a common value model, test a plain outcome reward, and give the value model more of the budget.

\textbf{Artifacts.}

\begin{itemize}
\item Code: \url{https://github.com/BertilBraun/LLM-Search-Lean-Proofs}
\item First run, model adapters: \url{https://huggingface.co/BertilBraun/lean4-prover-qwen3.5-4b-grpo-lora}
\item First run, search trees and training data: \url{https://huggingface.co/datasets/BertilBraun/lean4-search-grpo-qwen3.5-4b}
\item Follow-up study, policy and value adapters of every arm at phases 8 and 16: \url{https://huggingface.co/BertilBraun/lean4-prover-qwen3.5-4b-followup-arms-lora}
\end{itemize}

\FloatBarrier
\bibliographystyle{plainnat}
\bibliography{references}

\clearpage
\appendix

\section{The complete proof of the worked example}

The proof the search assembled from the three steps in Figure~\ref{fig:proof_example}, as Lean checked it. The bare \texttt{have} lines open a claim whose proof follows on the next lines; the search writes proofs in this flat form because it splits nested blocks into separate steps.

\begin{small}
\begin{verbatim}
theorem imo_1964_p1_2 (n : ℕ) : ¬7 ∣ 2 ^ n + 1 := by
  intro h
  have h₁ : (2^n + 1) % 7 = 0
  omega
  have h₂ : (2 : ℕ) ^ n % 7 = 1 ∨ (2 : ℕ) ^ n % 7 = 2 ∨ (2 : ℕ) ^ n % 7 = 4
  have : ∀ n : ℕ, (2 : ℕ) ^ n % 7 = 1 ∨ (2 : ℕ) ^ n % 7 = 2 ∨ (2 : ℕ) ^ n % 7 = 4
  intro n
  induction n with
  | zero =>
    simp
  | succ n ih =>
    cases ih with
    | inl h =>
      simp [Nat.pow_succ, Nat.mul_mod, h]
      <;> omega
    | inr h =>
      simp [Nat.pow_succ, Nat.mul_mod, h]
      <;> omega
  exact this n
  cases h₂ with
  | inl h₂ =>
    omega
  | inr h₂ =>
    cases h₂ with
    | inl h₂ =>
      omega
    | inr h₂ =>
      omega
\end{verbatim}
\end{small}

\section{Additional figures}

\begin{figure}[htbp]
\centering
\includegraphics[width=1.0\linewidth]{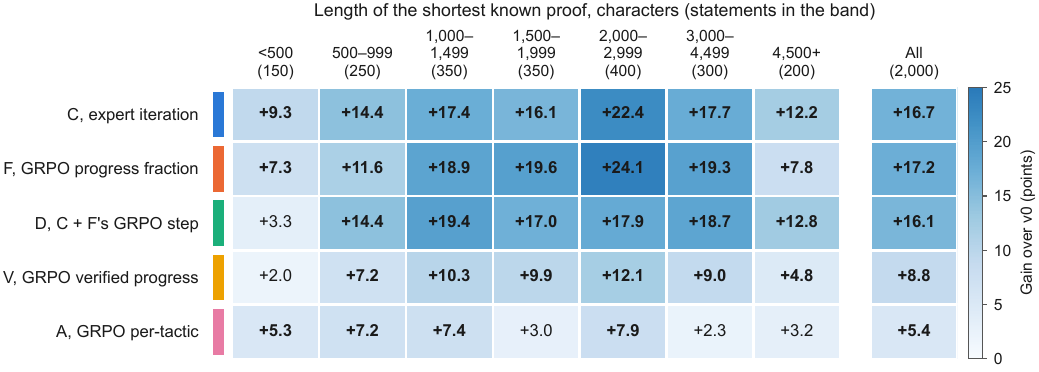}
\caption{Gain over v0 in points for each phase-16 checkpoint, by the length of the problems' shortest known proof (the benchmark's seven length groups, with the number of problems in each). Bold: the paired 95\% interval excludes zero. Compared directly with C (not shown), D's only significant difference is −6.0 points under 500 characters (−10.0 to −2.7), one of seven groups, which may be chance.}
\label{fig:bands}
\end{figure}

\begin{figure}[htbp]
\centering
\includegraphics[width=0.65\linewidth]{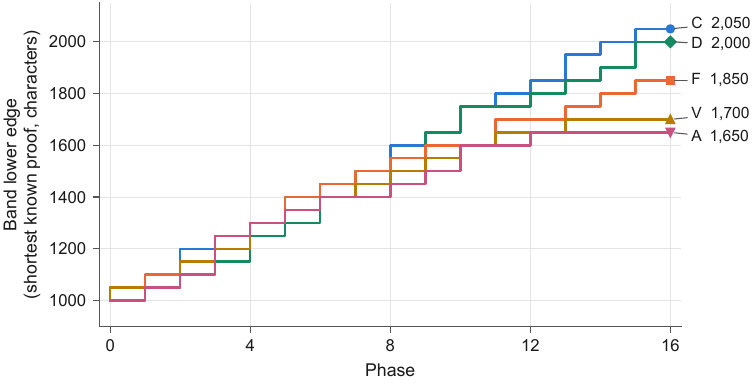}
\caption{The curriculum's difficulty threshold per arm: the lower edge of the band of statements it was trained on (shortest known proof, in characters) at the end of each phase; phase 0 is the starting band.}
\label{fig:curriculum}
\end{figure}

\section{Arm settings and the order of the runs}

\begin{table}[htbp]
\centering\footnotesize\setlength{\tabcolsep}{4pt}
\caption{What differed between the arms besides the policy update. Parameter change is the relative change of the adapter weights per phase.}
\label{tab:4}
\begin{tabularx}{\linewidth}{LLLLLL}
\toprule
\textbf{Arm} & \textbf{Learning rate (chosen by)} & \textbf{Schedule} & \textbf{Regularization} & \textbf{Trained on} & \textbf{Parameter change per phase} \\
\midrule
C & 5e-5 (offline fine-tuning run) & warm-up, decays to 10\% each round & 30\% Lean + 10\% maths replay by tokens & verified proofs of the last 4 phases, deduplicated & 2.0-3.4\% \\
A & 5e-5 (to match C; the rate test tied with 2e-5) & constant & replay weight 0.1; KL 0.01 to v0 (negligible) & all scored samples of the current phase & about 3x C's \\
V & 2e-5 (after A's drift) & constant & replay 0.1; KL 0.01 (negligible) & scored samples of the current phase & 2.3-3.6\% \\
F & 2e-5 & constant & replay 0.1; KL 0.01 (about 1\% of the policy loss) & scored samples of the current phase & 1.9-3.7\% \\
D & 2e-5 GRPO + 5e-5 fine-tuning & as F, then as C & as F and C; KL 10-73\% of the GRPO loss from phase 8 & both, in turn & 3.7-4.5\% (both updates) \\
B, A at 2e-5 & 2e-5 & constant & replay 0.1; KL 0.01 & samples of the current phase & 2.7-4.5\% \\
\bottomrule
\end{tabularx}
\end{table}

In D the fine-tuning round trained about 1.1M tokens per phase and the GRPO step 0.9-1.2M, so the two updates were of similar size.

\begin{table}[htbp]
\centering\small
\caption{The runs in order, with the decision rule set before each and what was decided.}
\label{tab:5}
\begin{tabularx}{\linewidth}{LLLL}
\toprule
\textbf{Run} & \textbf{Rule set in advance} & \textbf{Outcome} & \textbf{Decision} \\
\midrule
Baselines, value and policy swaps, explanations vs none & acceptance rule (stops < 1\%) & Sections 6.1 and 6.4 & sample with explanations \\
One-round learning-rate test (state test) & lower rate on a tie & 2e-5 and 5e-5 tie for per-tactic GRPO & 5e-5 for A, to match C \\
A, first attempt (5e-5) & stop on bare-claim drift & drift after 6 phases & stopped by hand; reward fixed \\
C (5e-5) & acceptance only & 1,049 & kept as reference \\
A, second attempt & stop on drift & blocks that made progress before failing were paid 85\% of a clean block & stopped after 6 phases; cap added \\
A, capped (third attempt) & stop on drift & 822 & D held back \\
Screens: A at 2e-5, B & screen rule on the state test (fixed before phase 4) & both fail & not continued \\
Screen V, extended to 16 & screen rule & fails the bare-claim guard by 1.1 points & extended after seeing the screen; 891 \\
Screen F, extended to 16 & extension planned before the screen & fails the validity criterion and two guards; F8 1,007, F16 1,059 & D defined as C plus F's GRPO step \\
D & rule for reading D against C at 16 phases & 1,036 & study ends \\
miniF2F-valid: C16, F16, D16, v0 & acceptance (stops < 5\%) & Table 3 &  \\
\bottomrule
\end{tabularx}
\end{table}

\section{Working with AI coding agents}

The author used AI coding agents (Claude Code) for most of the project's execution. This appendix describes how the work was divided and what worked.

\textbf{Division of work.} The author set the research questions and the rules for each experiment (what a run had to show to continue, and when it should stop), made the system design decisions, designed the analyses and reviewed their results, and decided what to work on next and what to drop. Examples are rejecting runs that would only re-measure baselines, holding arm D back until the GRPO results were understood, and the hypothesis that the credit assignment rather than GRPO itself was the problem, which motivated arms V and F. Coding agents implemented the system, ran the analyses and prepared summaries of them, checked implementations, and operated the rented machines (deploying code, starting and watching runs, collecting results).

\textbf{Implementation review.} The author's review procedure used separate agent sessions, which saw the code and the design but not the implementing session's conclusions, to check implementation changes; for most of the project each change had two such reviews. This caught real bugs before they cost machine time. One would have swapped the texts of two searches of the same problem, so a failing block would have been rewarded and the proof penalized; another was the precision loss at the serving handoff (Section 7). Reviews of experiment designs also found flaws, for example in a screen's decision rule and in D's schedule; the author decided how to fix them. Reviews were weakest where failures appear only on real hardware or over many training phases: before the first run, a reward gap that the policy later used (Section 5) had been reviewed and judged mostly closed.

\textbf{Written state.} The work ran on documents rather than conversation memory: a design document, a progress log of decisions and results, and a handoff note. This made it possible to resume after interruptions and to trace the results in this report back to their runs.

\textbf{Supervision of long runs.} Agents do not keep watch on their own, so the checks moved onto the machine itself: the scripts that chained the experiments stopped safely on failure and waited at marked points for the author's decisions.
\end{document}